\documentclass[letterpaper,10pt,journal,twoside]{IEEEtran}
\usepackage{graphicx}
\usepackage{notation}
\usepackage{booktabs}
\usepackage[ruled]{algorithm2e}
\usepackage[hidelinks]{hyperref}
\usepackage{cite}
\usepackage[table]{xcolor}

\definecolor{DiffGreen}{HTML}{CCFFF5}
\definecolor{DiffRed}{HTML}{FFE5EA}
\definecolor{DiffGreenText}{HTML}{00856F}
\definecolor{DiffRedText}{HTML}{B00020}

\newcommand{\PaperTitle}{Generalized Mean Reflected Mass\\for Subspace-Aware Robot
Motion and Impact Evaluation}
\newcommand{\PaperKeywords}{Dynamics, Robot Safety, Physical Human-Robot Interaction}
\newcommand{\PaperStart}[2]{#1#2}
\newcommand{\SupplementaryNote}{}

\newcommand{\PaperAuthors}{Chaoyue Fei, Hafsa Nouhi, Gaoyuan Liu, Tom Lefebvre,\\
  Bram Vanderborght, Frederik Ostyn, Guillaume Crevecoeur, and Greet
Van de Perre}
\newcommand{\PaperAffiliations}{%
  \thanks{Chaoyue Fei, Hafsa Nouhi, Gaoyuan Liu, Bram Vanderborght,
    and Greet Van de Perre are with BruBotics, Vrije Universiteit
    Brussel, 1050 Brussels, Belgium, and are affiliated with IMEC, 3001
    Leuven, Belgium. Chaoyue Fei is also with Ghent University, 9052
    Ghent, Belgium. Tom Lefebvre and Guillaume Crevecoeur are with
    Ghent University and affiliated with Flanders Make, 9052 Ghent,
    Belgium. Frederik Ostyn is with Eindhoven University of Technology,
5600 MB Eindhoven, Netherlands. Correspondence: \texttt{chaoyue.fei@vub.be}.}}
\newcommand{\PaperFunding}{This
work was supported by FWO research grants G0A9623N and 12APZ24N.}
\renewcommand{\SupplementaryNote}{%
  \footnote{\raggedright\urlstyle{same}Supplementary
materials: \url{https://chaoyuefei.github.io/gmrm/}.}}

\title{\PaperTitle}
\author{\PaperAuthors%
  \thanks{C.~Fei \textit{et al.}, “Generalized Mean Reflected Mass for Subspace-Aware Robot Motion and Impact Evaluation,”
    \textit{IEEE Robot. Autom. Lett.}, pp.~1--8, 2026,
  \href{https://ieeexplore.ieee.org/document/11846089/}{doi:~10.1109/LRA.2026.3763919}.}%
  \thanks{\PaperFunding}%
  \PaperAffiliations%
  \thanks{\copyright~2026 IEEE. Personal use of this material is permitted.
    Permission from IEEE must be obtained for all other uses, in any current or future media,
    including reprinting/republishing this material for advertising or promotional purposes,
    creating new collective works, for resale or redistribution to servers or lists,
or reuse of any copyrighted component of this work in other works.}}

\begin{document}
\markboth{IEEE Robotics and Automation Letters. Preprint Version.
Accepted December, 2026}%
{Fei \MakeLowercase{\textit{et al.}}: Generalized Mean Reflected Mass}
\maketitle

\begin{abstract}
  Reflected mass is widely used to assess collision severity in
  physical human--robot interaction. Mean reflected mass (MRM)
  summarizes this quantity by averaging over the full
  three-dimensional translational space. In rank-deficient or
  constrained settings, however, unreachable or task-irrelevant
  directions can dominate this average, and unbounded reflected mass
  causes MRM to diverge. We propose generalized mean reflected
  mass (GMRM), a dimension-adaptive metric that averages reflected
  mass over the reachable or task-specified subspace; it recovers MRM
  in full-rank three-dimensional task spaces and admits closed-form
  expressions for one- and two-dimensional subspaces. At the all-zero
  configuration of a SCARA manipulator, where the translational
  Jacobian has rank 2, GMRM was finite at \SI{1.04}{kg}, whereas MRM
  diverged; on a Franka Panda, GMRM optimization reduced reflected
  mass within the selected subspace while increasing it outside.
  Hardware experiments further showed that GMRM can support
  reflected-mass-based motion optimization and control. The results
  illustrate the importance of aligning the evaluation subspace with
  expected contact directions.
\end{abstract}


  \section{Introduction and related work}
\begin{table*}
  [t]
  \centering
  \caption{Comparison of KEM-derived measures by their physical
  units, evaluation domains, and behavior under rank deficiency}
  \label{tab:reflected_mass_metrics}
  \setlength{\tabcolsep}{3pt}
  \begin{tabular}{%
      >{\raggedright\arraybackslash}p{2.2cm}
      >{\centering\arraybackslash}m{7.0cm}
      >{\centering\arraybackslash}p{0.9cm}
      >{\raggedright\arraybackslash}p{2.6cm}
      >{\raggedright\arraybackslash}p{3.9cm}
    }
    \toprule
    Measure
    & Definition
    & Unit                    & Evaluation domain              &
    Rank-deficient behavior \\
    \midrule
    RM~\cite{khatib1995inertial} \cite{steinecker2022mean}
    &$\displaystyle
    m_{u}(\q,\vct{u})=\left(\vct{u}^{\top}\mat{\Lambda}_{v}^{-1}(\q)\vct{u}\right)^{-1}$
    & $\si{kg}$               & single direction $\vct{u}$     &
    \textcolor{DiffGreenText}{finite} if reachable;
    \textcolor{DiffRedText}{$\infty$} otherwise \\[0.2em]
    GIM~\cite{steinecker2022mean} \cite{walker1994impact}
    \cite{yoshikawa1985dynamic} &$\displaystyle
    w_{\mathrm{GIM}}(\q)=\sqrt{\det(\mat{\Lambda}_{v})}$
    & $\si{kg}^{\frac{3}{2}}$ & full space $\RR[3]$            &
    Undefined for rank-deficient $\Jv$ \\[0.2em]
    MRM~\cite{steinecker2022mean}
    &$\displaystyle
    \mrm(\q)=\operatorname{numel}(\mathcal{U})^{-1}\sum_{\vct{u}\in\mathcal{U}}m_{u}(\q,\vct{u})$
    & $\si{kg}$               & unit sphere $\mathbf{S}^{2}$   &
    \textcolor{DiffRedText}{$\infty$} from unreachable directions \\[0.2em]
    GMRM (Ours)
    & $\displaystyle \bar
    m_{\mathcal{S}}^{(r)}(\q)=\left|\mathbf{S}^{r-1}\right|^{-1}\int_{\mathbf{S}^{r-1}}m_{\mathcal{S}}^{(r)}(\q,\vct{\xi})\,d\sigma(\vct{\xi})$
    & $\si{kg}$               & unit sphere $\mathbf{S}^{r-1}$ &
    \textcolor{DiffGreenText}{finite} on reduced domain \\[0.2em]
    \bottomrule
  \end{tabular}

  \vspace{2pt}
  {\footnotesize\raggedright
    $\q$: configuration; $\Jv$: translational Jacobian,
    $r=\mathrm{rank}(\Jv)$; $\mat{\Lambda}_{v}$: translational kinetic
    energy matrix; $m_{u}(\q,\vct{u})$: reflected mass along unit
    direction $\vct{u}$; $\mathcal{U}$: finite set of sampled unit
    directions; $\mathbf{S}^{2},\mathbf{S}^{r-1}$: unit spheres in
    $\RR[3]$ and in the $r$-dimensional subspace $\mathcal{S}$;
    $\vct{\xi}\in\mathbf{S}^{r-1}$: unit direction in $\mathcal{S}$.
    Green text marks finite, physically interpretable reflected-mass
    values; red text marks degenerate or unbounded values. Full
  definitions in Secs.~\ref{sec:preliminaries} and~\ref{sec:methodology}.\par}
\end{table*}

\label{sec:introduction}

\begin{figure}[t]
  \centering
  \includegraphics[width=0.9\columnwidth]{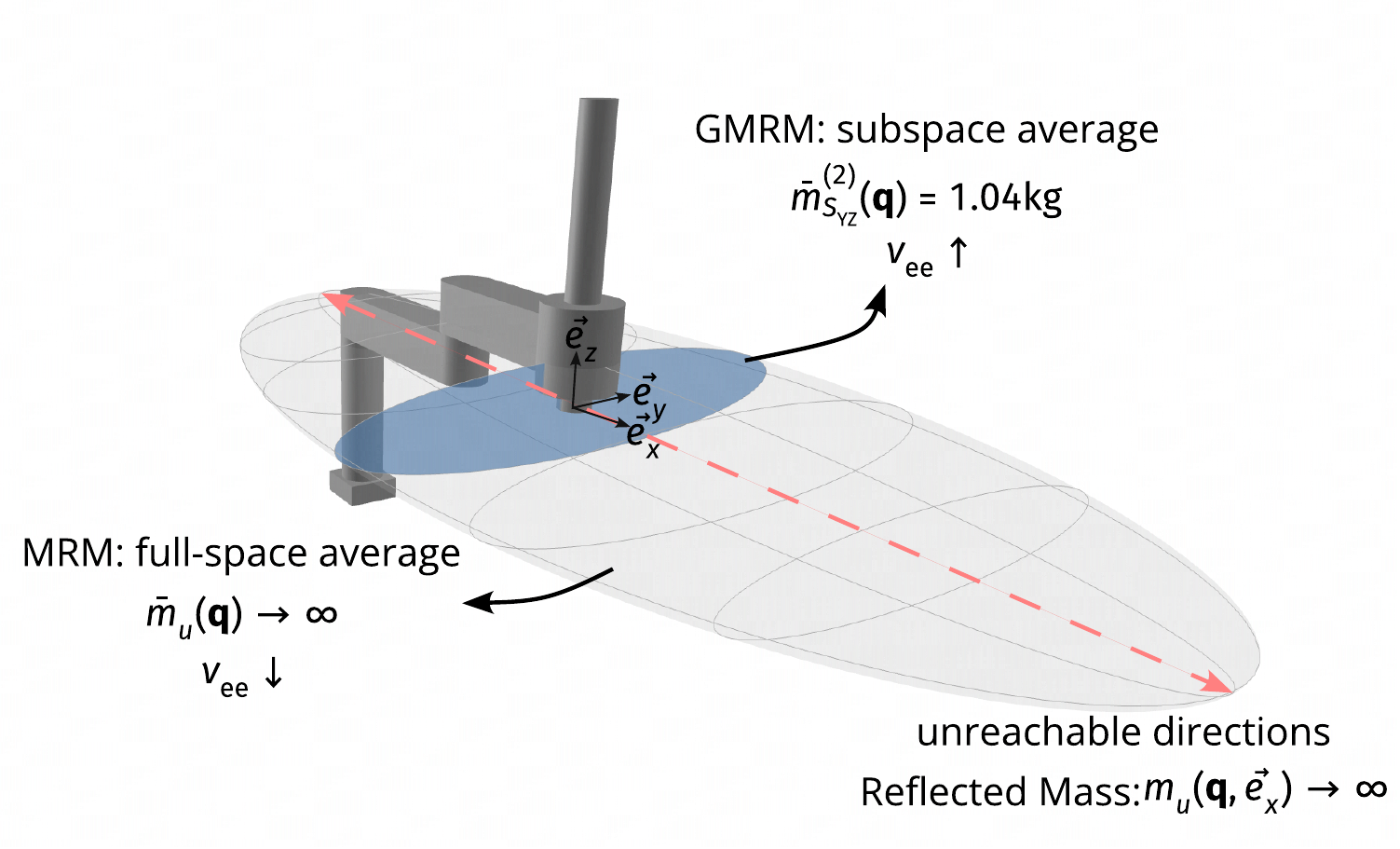}
  \caption{
    Mean reflected mass (MRM; gray ellipsoid) averages over the
    full three-dimensional direction domain, including the
    unreachable $\vec e_x$ direction (red dashed line), for which
    $m_u(\q,\vec e_x)\to\infty$. When used for speed limiting, the
    resulting divergence may lead to excessive speed reduction.
    Generalized mean reflected mass (GMRM; blue ellipse)
    restricts averaging to the reachable subspace
    $\mathcal{S}_{\text{YZ}}$, yielding $\gmrm[2]{\text{YZ}}(\q)=\SI{1.04}{kg}$.
  }
  \label{fig:gmrm_geometry}
\end{figure}

\PaperStart{I}{n} physical human--robot interaction (pHRI),
collision severity depends on multiple factors, including contact
geometry, impact velocity, and the mass reflected at the contact
\cite{haddadin2012making}. Reflected mass is therefore a key dynamic
quantity for safety assessment and motion optimization. Under
otherwise comparable contact conditions, reducing reflected mass can
increase the allowable safe velocity bound \cite{steinecker2022mean}
\cite{garant2024wholebody}. This makes reflected mass useful not only
for describing robot dynamics, but also for evaluating postures and
optimizing motion.

Reflected mass has been used in collision force modeling
\cite{haddadin2009requirements} \cite{caneschi2026modeling} and
safety assessment \cite{haddadin2012making} \cite{mansfeld2018safety}
\cite{kirschner2021notion}. It has also supported collision-aware
path planning \cite{ostyn2024improving} and manipulator design
\cite{she2018design}. It is determined by the joint-space mass matrix
and the translational Jacobian through the translational Cartesian
kinetic energy matrix (KEM) \cite{khatib1995inertial}
\cite{steinecker2022mean}, defined in Sec.~\ref{sec:preliminaries}.
At the end-effector of a given robot model, reflected mass depends on
the robot configuration and the considered contact or motion
direction \cite{khatib1995inertial}. This directional dependence
makes it difficult to characterize a robot posture using a single
reflected-mass value.

Table~\ref{tab:reflected_mass_metrics} compares several measures
computed from the Cartesian KEM by their physical units, evaluation
domains, and behavior under rank deficiency. The generalized
impact measure (GIM) \cite{walker1994impact} is a determinant-based
scalar that quantifies the effort to move the end-effector along
translational directions \cite{steinecker2022mean}
\cite{yoshikawa1985dynamic} and has no direct mass-unit
interpretation \cite{steinecker2022mean}. Mean reflected mass
(MRM) averages reflected mass over all 3D unit directions
\cite{steinecker2022mean}. It yields a direction-independent scalar
with units of $\si{kg}$ and represents the average reflected mass
across possible collision directions. MRM has also been used to
quantify perceived inertia in physical interaction, for example as a
transparency metric \cite{yiğit2026parallel}. This makes MRM
attractive for pHRI settings in which the contact direction is
unknown or varies across interaction tasks.

Classical MRM assumes a full-rank three-dimensional translational
task space. When the translational Jacobian loses rank, reflected
mass becomes unbounded along at least one unreachable direction,
causing full-space MRM to diverge. Kinematic rank loss alone does not
determine collision severity in other directions. When the singular
direction lies outside the motion or contact subspace of interest,
the divergent MRM does not characterize task-relevant reflected mass
and may impose an overly conservative velocity limit.
Fig.~\ref{fig:gmrm_geometry} illustrates this distinction on a SCARA
manipulator: full-space MRM includes the unreachable direction and
diverges, whereas GMRM averages over the reachable subspace and remains finite.

A common numerical response to singularity is to use a pseudoinverse
\cite{walker1994impact} or regularized construction
\cite{mansfeld2017improving}. Such operations can restore finite
numerical quantities, but they do not by themselves redefine the
directions over which reflected mass is averaged. As a result, the
metric may still assign reflected-mass contributions to directions
with no corresponding instantaneous motion. The core limitation is
therefore not only numerical singularity, but a mismatch between the
metric domain and the physically reachable or task-relevant
translational subspace.

The contribution of this paper is generalized mean reflected
mass (GMRM), a reflected-mass metric that averages over the
reachable or task-specified subspace rather than the full Cartesian
space. It recovers classical MRM in full-rank motion and remains
finite under rank deficiency.

Section~\ref{sec:preliminaries} reviews reflected mass and MRM.
Section~\ref{sec:methodology} develops GMRM and its closed-form
expressions. Section~\ref{sec:experiments} evaluates it on SCARA and
Franka Panda robots, suggesting that the averaging domain should
match expected contact directions. Code and videos support reproducibility.

  \section{Preliminaries}
\label{sec:preliminaries}

\begin{figure*}[t]
  \centering
  \includegraphics[width=1.8\columnwidth]{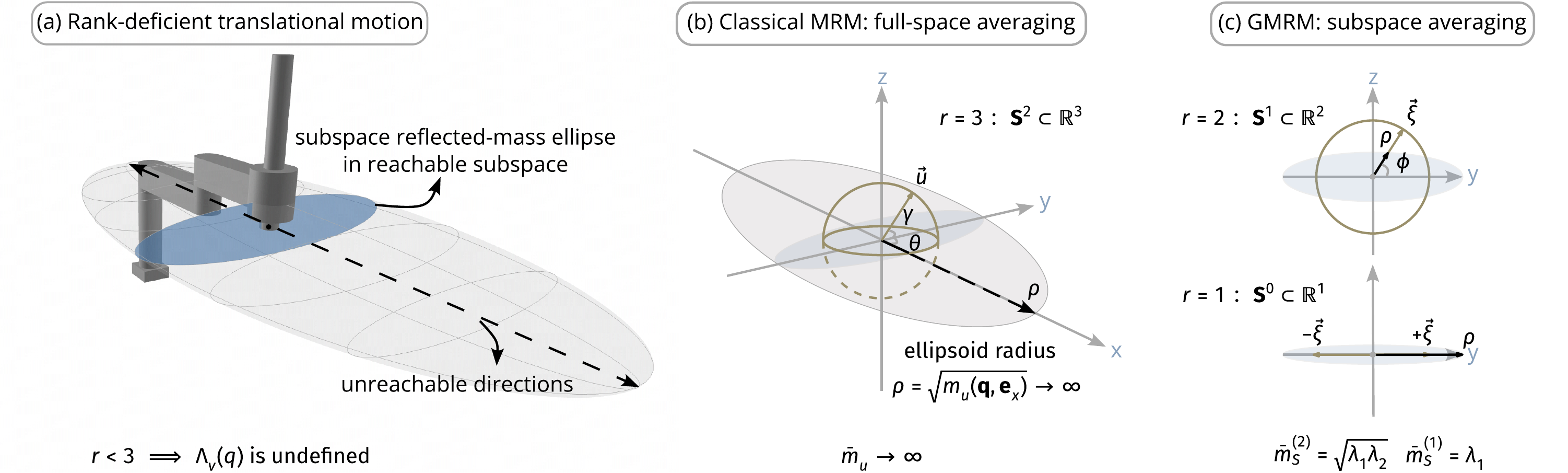}
  \caption{
    Restricting reflected-mass averaging to subspace keeps GMRM
    finite under rank deficiency, whereas full-space MRM diverges.
    (a) For $r=\rank(\Jv)<3$, unreachable directions make the
    full-space KEM $\LambdaV$ undefined. (b) Classical MRM averages
    over $\mathbf{S}^{2}\subset\RR[3]$, including directions where
    $\rho=\sqrt{m_u(\q,\vct{e}_x)}\to\infty$. (c) GMRM averages over
    $\mathbf{S}^{r-1}\subset\RR[r]$ and remains finite for $r=2$ and
    $r=1$. Here, $\q$ is the robot configuration, $\vct{u}$ is a
    full-space unit direction parameterized by $(\gamma,\theta)$,
    $\vct{\xi}$ is an intrinsic subspace unit direction parameterized
    by $\phi$, and $\lambda_i$ are the reduced-KEM eigenvalues.
  }
  \label{fig:system}
\end{figure*}

For an $n$-DoF manipulator with configuration $\q \in \RR[n]$, the
joint-space dynamics are
\begin{equation}
  \M(\q)\ddq + \C(\q,\dq)\dq + \gvec(\q) = \tauvec
\end{equation}
where $\M \in \RR[n \times n]$ is the joint-space mass matrix,
$\C(\q,\dq) \in \RR[n \times n]$ is the Coriolis and centrifugal
matrix, $\gvec \in \RR[n]$ is the gravity vector, and $\tauvec \in
\RR[n]$ is the joint torque vector.

The end-effector translational velocity is given by
\begin{equation}
  \dot{\mat{x}}= \Jv (\q)\dot{\q}
\end{equation}
where $\Jv \in \RR[3\times n]$ is the translational Jacobian.

\subsection{Reachable translational subspace}
At a given configuration $\q$, the set of achievable translational
velocities forms the subspace
\begin{equation}
  \mathcal{S}_{\mathcal{R}}(\q)
  = \{\, \dot{\mat{x}}\in\RR[3] \mid
  \dot{\mat{x}}=\Jv(\q)\dq,\ \dq \in \RR[n] \,\},
\end{equation}
which is the column space of $\Jv(\q)$. Let
$r=\dim(\mathcal{S}_{\mathcal{R}}(\q))=\mathrm{rank}(\Jv(\q))$. We
denote by $\mat{B}_{\mathcal{R}} (\q) \in \RR[3\times r]$ an
orthonormal basis of $\mathcal{S}_{\mathcal{R}}(\q)$.

\subsection{Translational KEM}
When the translational Jacobian has full row rank ($r=3$), the
translational kinetic energy matrix (KEM)
\cite{khatib1995inertial}\cite{steinecker2022mean} is
\begin{equation}
  \mat{\Lambda}_{v}(\q) =
  \Big(\Jv(\q)\,\M(\q)^{-1}\,\Jv(\q)^{\top}\Big)^{-1}\in \RR[3 \times 3].
\end{equation}
When $r<3$, $\Jv(\q)\M(\q)^{-1}\Jv(\q)^{\top}$ is singular, so the
full-space KEM is undefined. The reduced KEM used for rank-deficient
cases is defined in Eq.~\ref{eq:reduced_inertia}.

For a unit vector $\vct{u}\in \RR[3]$ specifying the evaluation
direction, the reflected mass~\cite{steinecker2022mean} in the full
translational space is defined as
\begin{equation}
  m_{u}(\q,\vct{u}) = \frac{1}{\vct{u}^{\top}\mat{\Lambda}_{v}^{-1}\vct{u}}.
  \label{eq:reflected_mass_full}
\end{equation}

The ellipsoid representing the root of reflected mass is shown in
Fig.~\ref{fig:system} (a) (b) and is described as:
\begin{equation}
  \vct{u}^{\top}\mat{\Lambda}_{v}^{-1}\vct{u}= 1,
\end{equation}
where along direction $\vct{u}$ the ellipsoid radius has length
$\rho=\sqrt{m_{u}(\q,\vct{u})}$. It can also be expressed as
\begin{equation}
  \frac{x^{2}}{a^{2}}+\frac{y^{2}}{b^{2}}+\frac{z^{2}}{c^{2}}=1
\end{equation}
where $a$, $b$, and $c$ are the lengths of the semi-principal axes of
the ellipsoid. Let $\sigma_i$ and $\lambda_i$ denote the
corresponding eigenvalues of $\mat{\Lambda}_{v}^{-1}$ and
$\mat{\Lambda}_{v}$, respectively. Then
\begin{equation}
  a=\frac{1}{\sqrt{\sigma_1}}=\sqrt{\lambda_1}, \;
  b=\frac{1}{\sqrt{\sigma_2}}=\sqrt{\lambda_2}, \;
  c=\frac{1}{\sqrt{\sigma_3}}=\sqrt{\lambda_3}.
\end{equation}

\subsection{Mean reflected mass}
The mean reflected mass (MRM) is the average reflected mass over all
unit directions. Let
\begin{equation}
  \mathbf{S}^{2}=\left\{\vct{u}\in\RR[3]\mid \normtwo{\vct{u}}=1\right\}
\end{equation}
denote the unit sphere in $\RR[3]$, and let
$\mathcal{U}\subset\mathbf{S}^{2}$ be a finite set of sampled unit
directions. The MRM is defined as \cite{steinecker2022mean}
\begin{equation}
  \bar{m}_{u}=\frac{1}{\operatorname{numel}(\mathcal{U})}
  \sum_{\vct{u}\in\mathcal{U}}m_{u}(\q,\vct{u}).
\end{equation}
Using the ellipsoid symmetry, the continuous average over
$\mathbf{S}^{2}$ can be evaluated over a single octant in spherical
coordinates \cite{steinecker2022mean}, as shown in Fig.~\ref{fig:system}(b):
\begin{equation}
  \begin{aligned}
    \bar{m}_{u} & =\frac{\int_0^{\pi / 2} \int_0^{\pi / 2} \rho^2
    \cos (\gamma) d \theta d \gamma}{\int_0^{\pi / 2} \int_0^{\pi /
    2} \cos (\gamma) d \theta d \gamma} \\
    & =\frac{2 \int_0^{\pi / 2} \int_0^{\pi / 2} \rho^2 \cos (\gamma)
    d \theta d \gamma}{\pi}
  \end{aligned}
  \label{eq:mrm_original}
\end{equation}
where
\begin{equation}
  \rho=\frac{a b c}{\sqrt{c^{2}\left(b^{2}\cos (\theta)^{2}+a^{2}\sin
  (\theta)^{2}\right) \cos (\gamma)^{2}+a^{2}b^{2}\sin (\gamma)^{2}}}.
\end{equation}

For clarity, we adopt the following notation throughout the paper.
The evaluation subspace is denoted by $\mathcal{S}$, and the robot
reachable subspace by $\mathcal{S}_{\mathcal{R}}$. The mean of a
scalar quantity $m$ is written as $\bar{m}$. The reflected-mass
metric associated with an $r$-dimensional subspace $\mathcal{S}$ is
denoted by $\bar{m}_{\mathcal{S}}^{(r)}$.

  \section{Methodology}
\label{sec:methodology}

The classical reflected-mass formulation assumes that $\Jv$ has full
rank, so the end-effector can move instantaneously in all
three translational directions. This assumption fails for planar
robots, constrained systems, and singular
configurations. In rank-deficient cases, directional reflected mass
is unbounded in at least one direction, causing full-space MRM to
diverge. The resulting scalar does not characterize reflected mass
within the reachable or task-specified translational subspace.

\subsection{Subspace and unit-sphere notation}
Let $\mathcal{S} \subseteq \RR[3]$ denote an $r$-dimensional
subspace, with $r=\dim (\mathcal{S})\le 3$. The dependence of
$\mathcal{S}$ and $r$ on $\q$ is omitted for notational simplicity.
We represent $\mathcal{S}$ by an orthonormal basis matrix
$\mat{B}_{\mathcal{S}}(\q) \in \RR[3 \times r]$ satisfying
\begin{align}
  \mat{B}_{\mathcal{S}}(\q)^{\top}\mat{B}_{\mathcal{S}}(\q)=\mat{I}_{r}, \\
  \mathrm{Range}\!\left(\mat{B}_{\mathcal{S}}(\q)\right)=\mathcal{S},
\end{align}
where $\mat{I}_{r}$ is the $r$-dimensional identity matrix.

We further denote the unit sphere in $\mathbb{R}^{r}$ by
\begin{equation}
  \mathbf{S}^{r-1} = \left\{\, \vct{\xi} \in \RR[r] \mid
  \normtwo{\vct{\xi}} = 1 \,\right\}.
\end{equation}

\subsection{Reduced KEM on subspace}
Let $\mat{A}_{v}(\q)=\Jv(\q)\M(\q)^{-1}\Jv(\q)^{\top}$ denote the
denominator of KEM. When $\Jv$ is rank deficient, $\mat{A}_{v}$
is singular, so the full-space KEM is undefined. We therefore use
the specified task subspace as the candidate evaluation subspace when
one is provided; otherwise, we use the full translational space.

Let $\mat{B}_{0}\in\RR[3\times d]$ be an orthonormal basis of the
candidate subspace, and restrict $\mat{A}_{v}$ to this subspace:
\begin{equation}
  \mat{A}_{0}(\q)=\mat{B}_{0}^{\top}\mat{A}_{v}(\q)\mat{B}_{0}.
\end{equation}
Let $\mat{U}_{+}(\q)\in\RR[d\times r]$ contain the eigenvectors of
$\mat{A}_{0}(\q)$ whose eigenvalues exceed a small tolerance
$\varepsilon$. Using these eigenvectors, we define an orthonormal
basis of the effective evaluation subspace $\mathcal{S}$:
\begin{equation}
  \mat{B}_{\mathcal{S}}(\q)=\mat{B}_{0}\mat{U}_{+}(\q)\in\RR[3\times r].
\end{equation}
The reduced translational KEM is defined as
\begin{equation}
  \mat{\Lambda}_{\mathcal{S}}(\q)
  =
  \left(
    \mat{B}_{\mathcal{S}}(\q)^{\top}
    \mat{A}_{v}(\q)
    \mat{B}_{\mathcal{S}}(\q)
  \right)^{-1}
  \in \RR[r \times r].
  \label{eq:reduced_inertia}
\end{equation}
Equivalently, if $\sigma_i>\varepsilon$, $i=1,\ldots,r$, are the
retained eigenvalues of $\mat{A}_{0}$, then
$\mat{\Lambda}_{\mathcal{S}}=\operatorname{diag}(1/\sigma_i)=\operatorname{diag}(\lambda_i)$
in the basis $\mat{B}_{\mathcal{S}}$, with $\lambda_i=1/\sigma_i$.

When the candidate subspace is the full translational space, the
positive modes of $\mat{A}_{v}$ span the reachable translational
subspace. Eq.~\ref{eq:reduced_inertia} then becomes
\begin{equation}
  \mat{\Lambda}_{\mathcal{S}_{\mathcal{R}}}(\q)
  =
  \left(
    \mat{B}_{\mathcal{R}}(\q)^{\top}
    \mat{A}_{v}(\q)
    \mat{B}_{\mathcal{R}}(\q)
  \right)^{-1}
  \in \RR[r \times r].
  \label{eq:reduced_inertia_reachable}
\end{equation}
Here, $\mat{B}_{\mathcal{R}}\in \RR[3 \times r]$ is an orthonormal
basis of the reachable translational subspace, and
$r=\mathrm{rank}(\Jv(\q))=\mathrm{rank}(\mat{A}_{v}(\q))$ is the
number of instantaneously reachable Cartesian translational directions.

Restricting averaging to the reachable subspace is physically
motivated, not merely numerical. Directions orthogonal to this
subspace lie in the null space of $\mat{A}_{v}(\q)$, so their
directional reflected mass is unbounded, causing full-space MRM to
diverge. GMRM therefore summarizes inertial behavior only over
instantaneously reachable motion directions; it is not intended to
predict collision responses for arbitrary contact scenarios. Such
predictions additionally require the contact direction, attainable
pre-impact velocity, and controller behavior near rank deficiency,
which are beyond the KEM-based formulation considered here.

\subsection{Generalized mean reflected mass}
The directional reflected mass on the effective evaluation subspace
$\mathcal{S}$ is defined as
\begin{equation}
  m_{\mathcal{S}}^{(r)}(\bm q,\bm\xi) =
  \frac{1}{\bm\xi^{\top}\Lambda_{\mathcal{S}}(\bm
  q)^{-1}\bm\xi}\label{eq:dir_mass_subspace}
\end{equation}
where $\vct{\xi}\in\mathbf{S}^{r-1}\subset\RR[r]$ is a unit direction
in the intrinsic coordinates of $\mathcal{S}$, and
$\vct{u}=\mat{B}_{\mathcal{S}}(\q)\vct{\xi}\in\mathcal{S}$ is the
corresponding Cartesian unit direction.
We define the generalized mean reflected mass (GMRM) as
\begin{equation}
  \bar m_{\mathcal{S}}^{(r)}(\boldsymbol{q}) =
  \frac{1}{\left|\mathbf{S}^{r-1}\right|}
  \int_{\mathbf{S}^{r-1}}m_{\mathcal{S}}^{(r)}(\bm q,\bm \xi)\,
  d\sigma(\bm \xi) \label{eq:gmrm}
\end{equation}
where $\left|\mathbf{S}^{r-1}\right|$ is the surface area of
$\mathbf{S}^{r-1}$ and $d\sigma(\vct{\xi})$ is its surface measure.
Under rank deficiency, the classical MRM domain in
Fig.~\ref{fig:system}(b) includes unreachable directions. By
contrast, the GMRM domain in Fig.~\ref{fig:system}(c) excludes these
directions and, when a task subspace is specified, directions outside
that subspace. Eq.~\ref{eq:gmrm} recovers the original 3D MRM for
$r=3$ and defines the planar and linear averages for $r=2$ and
$r=1$, respectively.

As summarized in Table~\ref{tab:reflected_mass_metrics}, GMRM extends
the existing reflected-mass metrics. Because it is defined through
the reduced KEM $\mathbf{\Lambda}_{\mathcal{S}}(\q)$, GMRM remains
well-defined on the effective evaluation subspace and adapts to its dimension.

\subsection{Closed-form solutions}
Eq.~\ref{eq:gmrm} averages the directional reflected mass over the
intrinsic unit sphere $\mathbf{S}^{r-1}$ of the effective evaluation
subspace. The resulting computation is summarized in
Algorithm~\ref{alg:gmr_metrics}. For $r=3$, this recovers the
original MRM definition in Eq.~\ref{eq:mrm_original}; for $r<3$, the
lower-dimensional domains yield the following closed-form expressions.
\subsubsection{\texorpdfstring{$r = 2$}{r = 2}}
The reduced KEM is
\begin{equation}
  \mathbf{\Lambda}_{\mathcal{S}}=
  \begin{bmatrix}
    \lambda_{1} & 0           \\
    0           & \lambda_{2}
  \end{bmatrix}, \qquad \lambda_{1}, \lambda_{2}> 0.
\end{equation}
The ellipse representing the root of reflected mass is
\begin{equation}
  \frac{x^{2}}{a^{2}}+ \frac{y^{2}}{b^{2}}= 1,
\end{equation}
where $a = \sqrt{\lambda_{1}}$ and $b = \sqrt{\lambda_{2}}$ are the
semi-axes. For a unit evaluation direction defined by the
polar angle $\phi \in [0,2\pi)$, the directional reflected mass can
be written as
\begin{equation}
  m_{\mathcal{S}}^{(2)}(\phi) =
  \frac{\lambda_{1}\lambda_{2}}{\lambda_{2}\cos^{2}\phi+\lambda_{1}\sin^{2}\phi}.
\end{equation}
As illustrated in Fig.~\ref{fig:system}(c), the GMRM is then obtained
by averaging over the unit circle $\mathbf{S}^{1}$:
\begin{equation}
  \bar{m}_{\mathcal{S}}^{(2)}= \frac{1}{2 \pi}\int_{0}^{2
  \pi}m_{\mathcal{S}}^{(2)}(\phi)\, d \phi,
\end{equation}
which yields the geometric mean of the principal directional reflected masses:
\begin{equation}
  \bar{m}_{\mathcal{S}}^{(2)}= \sqrt{\lambda_{1}\lambda_{2}}.
  \label{eq:gmrm_dim2}
\end{equation}
In two dimensions, GMRM equals the determinant-based GIM
evaluated on the same reduced KEM. Both represent the uniform
directional average of reflected mass. GMRM retains this
interpretation in kilograms across dimensions. For GIM,
dimension-dependent units make a consistent mass interpretation less
straightforward.
\subsubsection{\texorpdfstring{$r = 1$}{r = 1}}
For a one-dimensional effective evaluation subspace,
\begin{equation}
  \mathbf{\Lambda}_{\mathcal{S}}= [\lambda_{1}], \qquad
  \lambda_{1}>0, \qquad
  \mathbf{S}^{0}= \{-1, +1\}.
\end{equation}
Since the directional reflected mass equals $\lambda_{1}$ for both
elements of $\mathbf{S}^{0}$,
\begin{equation}
  \bar{m}_{\mathcal{S}}^{(1)}
  = \frac{1}{2}(\lambda_{1}+ \lambda_{1}) = \lambda_{1}.
\end{equation}
Thus, for $r\le2$, the closed-form solutions reduce the computation
to the retained eigenvalues of the reduced KEM.
Algorithm~\ref{alg:gmr_metrics} implements this procedure by
projecting $\mat{A}_{v}$ onto a candidate subspace, retaining its
reachable modes, and applying the expression for the resulting dimension $r$.
{
  \setlength{\algomargin}{0pt}
  \begin{algorithm}[t]
    \normalcolor
    \DontPrintSemicolon
    \SetAlgoNoLine
    \caption{Compute GMRM on a reachable or task-specified subspace}
    \label{alg:gmr_metrics} \SetKwInOut{Input}{Input}\SetKwInOut{Output}{Output}
    \Input{$\q,\,\M(\q),\,\Jv(\q)$; optional orthonormal candidate
    basis $\mat{B}_{0}$; tolerance $\varepsilon$}
    \Output{$\bar m_{\mathcal{S}}^{(r)}(\q)$, subspace dimension $r$,
    basis $\mat{B}_{\mathcal{S}}$} \BlankLine

    \textbf{Step 1: define the candidate subspace}\;
    Set $\mat{B}_{0}\leftarrow\mat{I}_{3}$ if no candidate basis is specified\;
    Compute $\mat{A}_{v}\leftarrow \Jv\M^{-1}\Jv^{\top}$\;
    Project it onto the candidate subspace:
    $\mat{A}_{0}\leftarrow\mat{B}_{0}^{\top}\mat{A}_{v}\mat{B}_{0}$\;
    Compute
    $[\mat{U},\boldsymbol{\sigma}]\leftarrow\operatorname{eig}(\mat{A}_{0})$\;
    \BlankLine

    \textbf{Step 2: retain reachable modes}\;
    Retain modes
    $\mathcal{I}\leftarrow\{i\mid\sigma_i>\varepsilon\}$; set
    $r\leftarrow|\mathcal{I}|$\;
    Set the reachable basis
    $\mat{B}_{\mathcal{S}}\leftarrow\mat{B}_{0}\mat{U}_{[:,\mathcal{I}]}$\;
    Convert the retained eigenvalues to reduced-KEM eigenvalues
    $\lambda_i\leftarrow1/\sigma_i,\ i\in\mathcal{I}$\;
    Set
    $\mat{\Lambda}_{\mathcal{S}}\leftarrow\operatorname{diag}(\lambda_i)_{i\in\mathcal{I}}$\;
    \BlankLine

    \textbf{Step 3: average over the retained dimension}\;
    $\bar m_{\mathcal{S}}^{(r)}\leftarrow
    \begin{cases}
      \lambda_1,                                                   & r=1, \\
      \sqrt{\lambda_1\lambda_2},                                   & r=2, \\
      \text{Eq.~\ref{eq:mrm_original} on } \mat{\Lambda}_{\mathcal{S}}, & r=3.
    \end{cases}$\;
  \end{algorithm}
}

  \section{Experiments}
\label{sec:experiments}
This section evaluates GMRM at three levels: numerical consistency
under rank deficiency, task-specified motion optimization, and
physical impact behavior. First, a numerical study of a
rank-deficient SCARA manipulator verifies that the closed-form GMRM
value remains finite and agrees with Monte Carlo estimation in the
reachable subspace. Second, a 7-DoF Franka Panda simulation on a
circular path compares task-specified GMRM with full-space MRM in
terms of reflected-mass profiles and optimized trajectories. Third, a
hardware experiment tests whether QP-based GMRM redundancy resolution
preserves the intended metric ordering and produces measurable
changes in impact force.

\subsection{Experiment 1: closed-form GMRM validation}

This experiment uses a rank-deficient configuration to verify that
GMRM remains finite and physically interpretable when Cartesian
mobility is directionally constrained.

\begin{figure}[t]
  \centering
  \includegraphics[width=0.9\columnwidth]{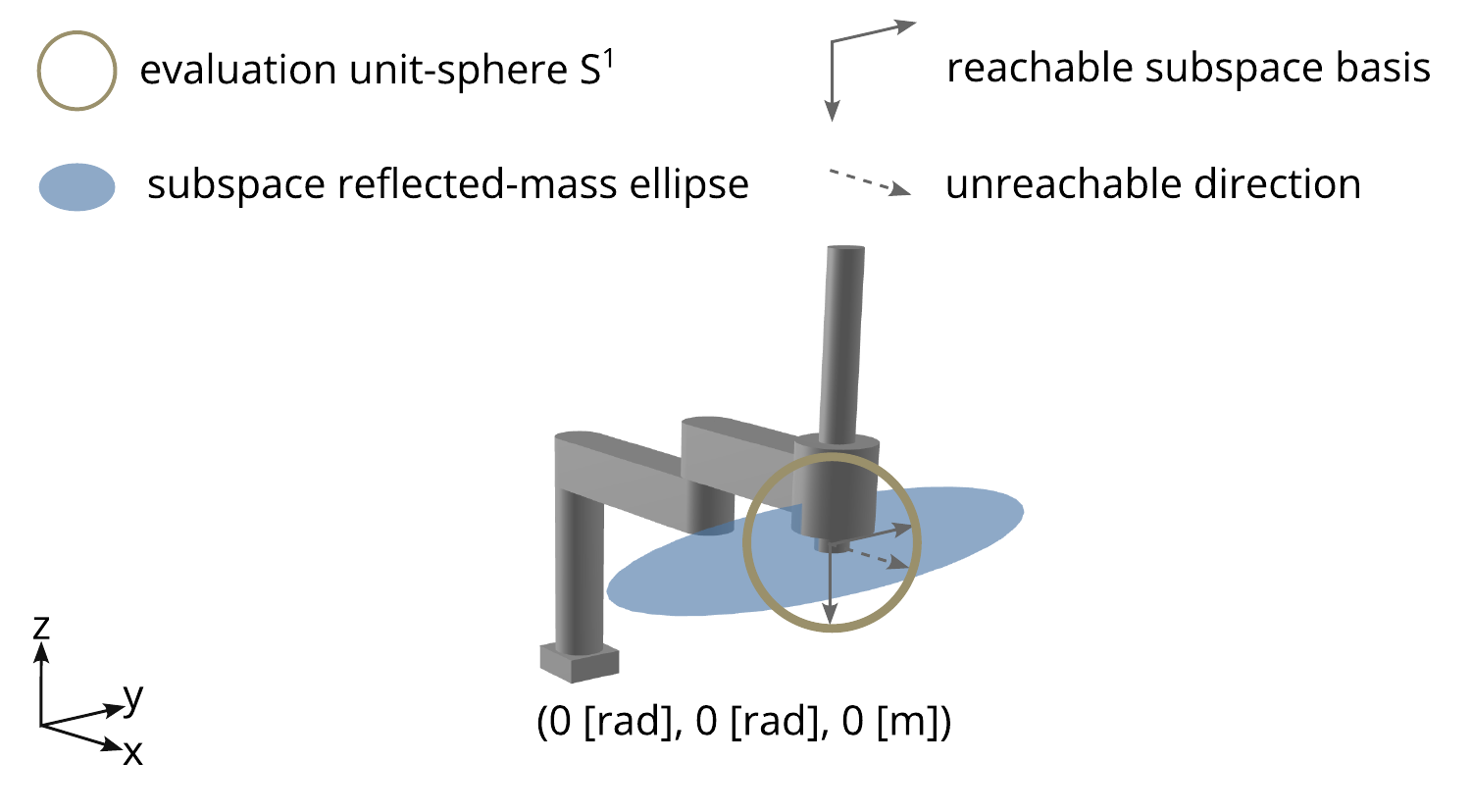}
  \caption{The SCARA manipulator \cite{mulugeta2026scara} at the
    all-zero configuration, where the translational Jacobian has rank
    2. The blue ellipse represents the root of the reflected mass in
  the reachable 2D subspace.}
  \label{fig:scara}
\end{figure}

The SCARA robot \cite{mulugeta2026scara} in Fig.~\ref{fig:scara}, has
3 DoF, with two revolute joints followed by one
prismatic joint. At the all-zero configuration, the two
revolute-joint translational velocity directions become collinear, so the
translational Jacobian loses one planar direction and the manipulator
has only 2D translational mobility. Therefore, the
closed-form solution of the proposed GMRM in Eq.~\eqref{eq:gmrm_dim2}
applies. We numerically compare the GMRM value at the all-zero
configuration using two methods: (1) Monte Carlo integration
$\hat{\bar m}_{\mathcal{S}_{\mathcal{R}},N}^{(2)}$ over $N$ uniformly
sampled unit directions on $\mathbf{S}^{1}$ in the reachable 2D
subspace; and (2) the closed-form solution
$\bar m_{\mathcal{S}_{\mathcal{R}}}^{(2)}$.

\begin{figure}[t]
  \centering
  \includegraphics[width=0.9\columnwidth]{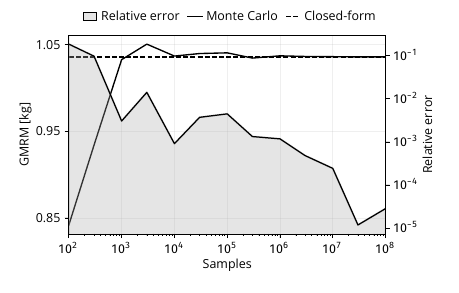}
  \caption{At the all-zero SCARA configuration, convergence of the
    Monte Carlo GMRM estimate $\hat{\bar
    m}_{\mathcal{S}_{\mathcal{R}},N}^{(2)}$ to the closed-form value
    $\bar m_{\mathcal{S}_{\mathcal{R}}}^{(2)}$ verifies the finite
  reflected-mass estimate in the reachable subspace.}
  \label{fig:scara_mc_cf}
\end{figure}

Figure \ref{fig:scara_mc_cf} shows that as the number of samples $N$
increases, $\hat{\bar m}_{\mathcal{S}_{\mathcal{R}},N}^{(2)}$
converges to the closed-form solution $\bar
m_{\mathcal{S}_{\mathcal{R}}}^{(2)}$, confirming numerical agreement
with the derivation. In contrast, the conventional MRM
includes the unreachable direction associated with the rank
deficiency and diverges to infinity at this configuration. If used for
speed limiting, this value could make the robot slow down
excessively. GMRM avoids it by averaging only over the reachable
subspace, yielding a finite reflected mass of $\SI{1.04}{kg}$.

\begin{figure}[t]
  \centering
  \includegraphics[width=0.9\columnwidth]{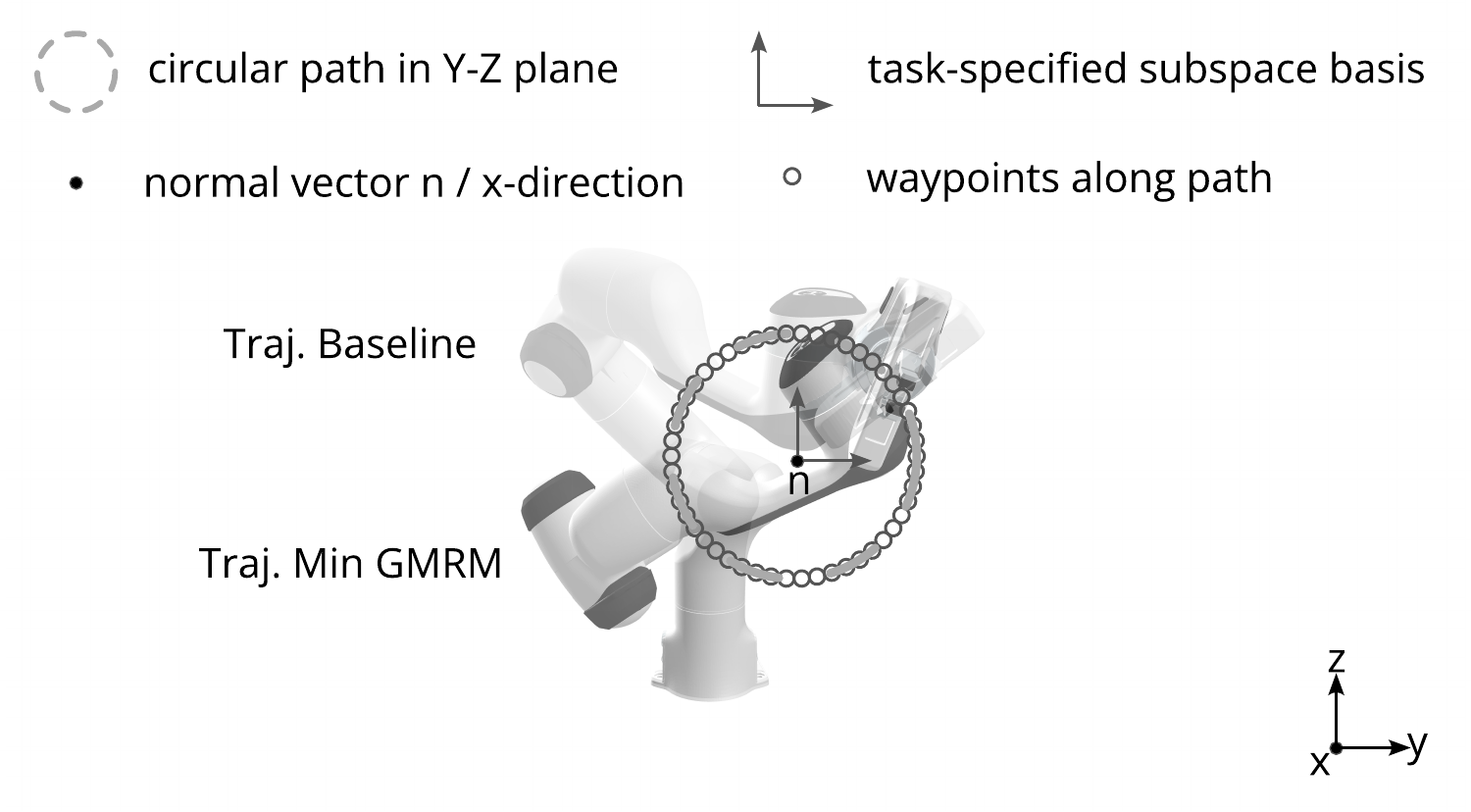}
  \caption{Panda robot following a circular path in the Y--Z plane
    with normal $\mathbf{n}=(1,0,0)^{\top}$; each waypoint admits
    redundant joint configurations. The task supports two analyses: a
    fixed-path comparison of task-specified GMRM, MRM, and
    normal-direction reflected mass, and trajectory optimization under
  GMRM and MRM objectives.}
  \label{fig:two_panda}
\end{figure}

\subsection{Experiment 2: task-constrained trajectory optimization}
\label{sec:exp_task_traj}

In this simulation, we first study reflected-mass behavior under a
task-specified evaluation subspace and then examine how the choice of
reflected-mass objective affects trajectory optimization. The 7-DoF
Franka Panda robot follows the circular Cartesian path shown in
Fig.~\ref{fig:two_panda}, discretized into $\Nw$ waypoints. The path
lies in the Y--Z plane with unit normal vector $\mathbf{n} = [1, 0,
0]^{\top}$, and this plane is used as the task-specified candidate
evaluation subspace for GMRM, with orthonormal basis $\mathbf{B}_{0}
= [(0, 1, 0)^{\top}, (0, 0, 1)^{\top}]$. Thus, this experiment
explicitly contrasts the full Cartesian averaging domain of MRM with
the task-specified Y--Z evaluation subspace used by GMRM.

\begin{figure}[t]
  \centering
  \includegraphics[width=0.9\columnwidth]{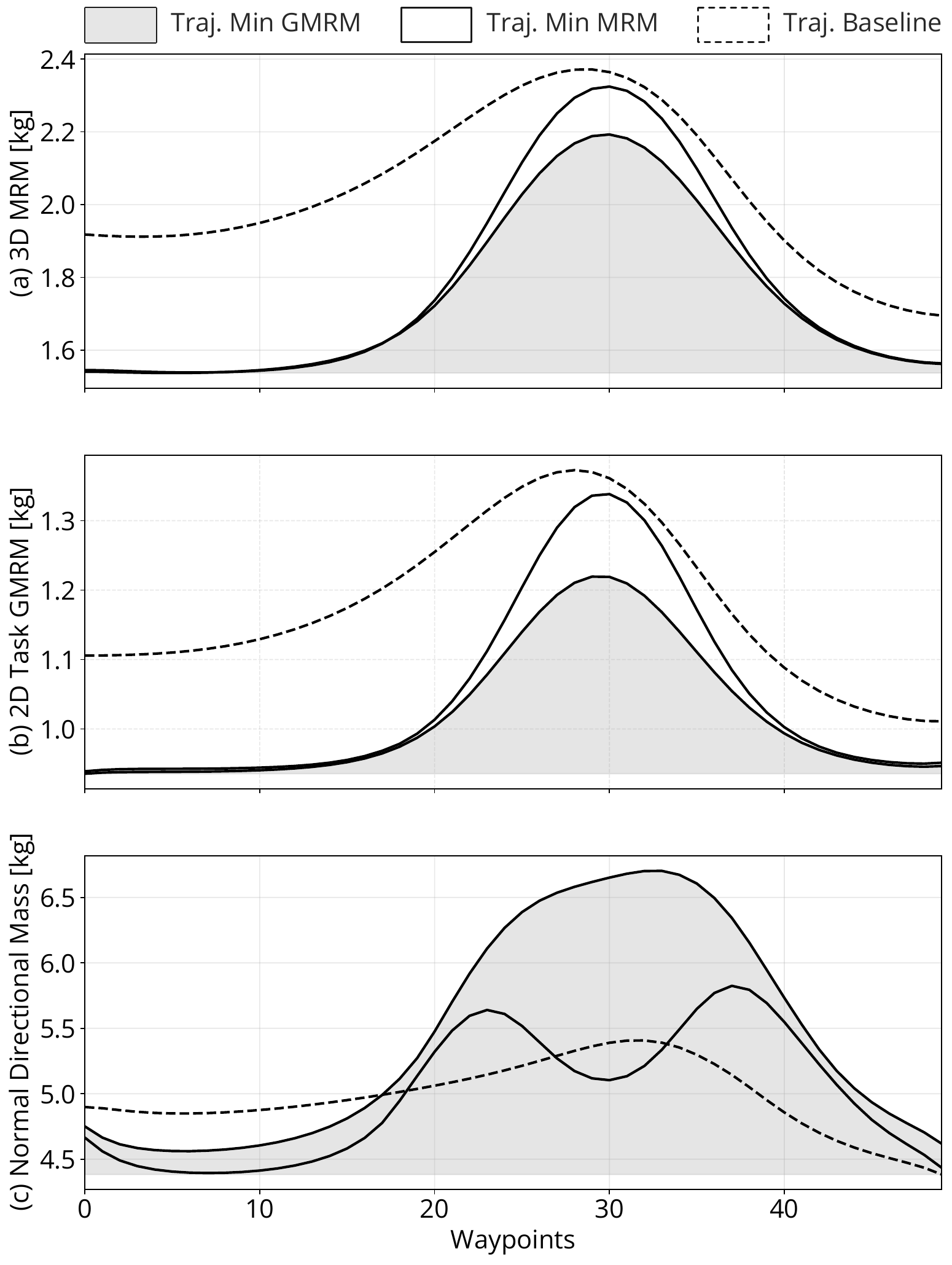}
  \caption{Task-specified GMRM optimizes a different reflected-mass
    profile from full-space MRM. The three panels report (a) full-space
    MRM, (b) Y--Z GMRM, and (c) normal-direction reflected mass along
    the same circular path for the baseline, MRM-optimized, and
    GMRM-optimized trajectories. The GMRM-optimized trajectory lowers
    reflected mass in the Y--Z evaluation subspace while increasing it
    in the task-normal direction, showing the trade-off induced by
  restricting the averaging domain.}
  \label{fig:tri_traj_compare}
\end{figure}

We optimize the joint trajectory $\left\{
\boldsymbol{q}_{i}\right\}_{i=1}^{\Nw}$ for the desired Cartesian
waypoints using a soft tracking objective and joint-limit constraints:
\begin{equation*}
  \begin{aligned}
    \min_{\left\{ \boldsymbol{q}_{i}\right\}_{i=1}^{\Nw}} \quad
    & w_{\text{track}} \sum_{i=1}^{\Nw}
    \mathcal{L}_{\text{track}}(\boldsymbol{q}_{i})
    + w_{\text{mass}} \sum_{i=1}^{\Nw}
    \mathcal{L}_{\text{mass}}(\boldsymbol{q}_{i}; \eta) \\
    & + w_{\text{smooth}} \sum_{i=1}^{\Nw-1}
    \mathcal{L}_{\text{smooth}}(\boldsymbol{q}_{i}, \boldsymbol{q}_{i+1}) \\
    \text{subject to} \quad
    & \boldsymbol{q}^{-} \leq \boldsymbol{q}_{i} \leq \boldsymbol{q}^{+},
  \end{aligned}
\end{equation*}
where $\eta \in \{\text{MRM}, \gmrm[2]{\text{YZ}}\}$ denotes the
reflected-mass metric used in the optimization objective. The three
loss terms are
\begin{align*}
  \mathcal{L}_{\text{track}}(\boldsymbol{q}_{i})
  &= \normtwo{p(\boldsymbol{q}_{i}) - p_{i}^{d}}^{2}
  + \normtwo{R_{z}(\boldsymbol{q}_{i}) - r_{z}^{d}}^{2}, \\
  \mathcal{L}_{\text{mass}}(\boldsymbol{q}_{i}; \eta) &=
  m_{\eta}(\boldsymbol{q}_{i}), \\
  \mathcal{L}_{\text{smooth}}(\boldsymbol{q}_{i}, \boldsymbol{q}_{i+1})
  &= \normtwo{\boldsymbol{q}_{i+1} - \boldsymbol{q}_{i}}^{2},
\end{align*}
where $p(\boldsymbol{q}_{i})$ and $p_{i}^{d}$ are the actual and
desired end-effector positions at waypoint $i$,
$R_{z}(\boldsymbol{q}_{i})$ and $r_{z}^{d}$ are the actual and
desired end-effector $z$-axes, and $m_{\eta}$ is the chosen
reflected-mass metric. The tracking loss penalizes pose error, the
mass loss penalizes reflected mass, and the smoothness loss penalizes
large joint steps.

The weights $w_{\text{track}}$, $w_{\text{mass}}$, and
$w_{\text{smooth}}$ balance task tracking, reflected-mass reduction,
and motion smoothness. In our experiments, we set $w_{\text{track}} =
100$, $w_{\text{mass}} = 0.1$, and $w_{\text{smooth}} = 1$. To
improve convergence and ensure a consistent initialization across
objective choices, we adopt a two-stage optimization strategy: we
first solve a tracking-only problem with $w_{\text{mass}} = 0$ to
obtain a feasible baseline trajectory, and then warm-start the
reflected-mass-aware optimization from this solution. The resulting
nonlinear program is solved using IPOPT with a tolerance of $10^{-4}$.

Figure~\ref{fig:tri_traj_compare} compares the baseline (dashed),
MRM-optimized, and GMRM-optimized trajectories using three metrics:
full-space MRM~(a), task-specified GMRM over the Y--Z subspace~(b),
and reflected mass along the normal direction~(c).

The dashed baseline profiles show that the metrics differ before
optimization. The baseline full-space MRM remains below about
\qty{2.5}{kg}, whereas the corresponding Y--Z GMRM remains below
about \qty{1.4}{kg}. The normal-direction reflected mass is on a
larger scale and approaches \qty{5.5}{kg}. Thus, even before
optimization, MRM and task-specified GMRM define different
optimization targets: reducing the full-space average is not the same
as reducing reflected mass within the task-relevant subspace.

The optimized trajectories then shape these profiles differently. In
panel~(a), both optimized trajectories reduce the full-space MRM
relative to the baseline; in this setting, the GMRM-optimized
trajectory also achieves a lower full-space MRM profile, although
this metric is not its direct objective. In panel~(b), the
GMRM-optimized trajectory attains the lowest reflected mass inside
the Y--Z subspace, below both the baseline and the MRM-optimized
trajectory. In panel~(c), however, the GMRM-optimized trajectory has
the highest normal-direction reflected mass, indicating that reducing
mass within the Y--Z subspace can come at the cost of increasing mass
in the task-normal direction. Each objective therefore lowers
reflected mass in its own averaging domain, while the GMRM objective
exposes the trade-off between task-relevant and task-irrelevant directions.

These findings show that a lower full-space average does not
necessarily imply lower reflected mass along every direction. When
reflected mass is anisotropic, full-space MRM can obscure large
values along contact-relevant directions by averaging them with lower
values in other directions. The averaging domain should therefore
reflect the expected contact directions: when contact is confined to
a known task subspace, task-specified GMRM limits the average to that
subspace, although reducing this average may increase reflected mass
in excluded directions. When no directional prior is available,
full-space MRM provides a direction-independent summary, but it
should be interpreted together with directional values when
anisotropy is pronounced.

\begin{table*}[t]
  \centering
  \caption{Metric ordering at the pre-collision and collision
  configurations for $\gmrm[2]{\text{XZ}}$- and $\mrm$-based optimization.}
  \label{tab:ordering}
  {
    \renewcommand{\arraystretch}{1.5}
    \begin{tabular}{cccccccc}
      \toprule
      Metric                & $|\vct{v}_{\text{c}}|$ & $m_{\min}$ at
      $\Tpre$ & $m_{\max}$ at $\Tpre$ &$\Delta$ at $\Tpre$
      & $m_{\min}$ at $\Tcol$ & $m_{\max}$ at $\Tcol$ & $\Delta$ at $\Tcol$ \\
      \midrule
      $\gmrm[2]{\text{XZ}}$ & \qty{0.3}{m/s}         & \qty{4.26}{kg}
      & \qty{5.75}{kg}        & \cellcolor{DiffGreen}$+1.49$
      ($+35.0\%$) & \qty{4.49}{kg}        & \qty{4.99}{kg}        &
      \cellcolor{DiffGreen}$+0.50$ ($+11.2\%$) \\
      $\gmrm[2]{\text{XZ}}$ & \qty{0.5}{m/s}         & \qty{4.26}{kg}
      & \qty{5.75}{kg}        & \cellcolor{DiffGreen}$+1.49$
      ($+34.9\%$) & \qty{4.53}{kg}        & \qty{5.02}{kg}        &
      \cellcolor{DiffGreen}$+0.49$ ($+10.7\%$) \\
      $\mrm$                & \qty{0.3}{m/s}         & \qty{4.24}{kg}
      & \qty{4.72}{kg}        & \cellcolor{DiffGreen}$+0.48$
      ($+11.4\%$) & \qty{4.54}{kg}        & \qty{4.50}{kg}        &
      \cellcolor{DiffRed}$-0.04$ ($-0.9\%$) \\
      $\mrm$                & \qty{0.5}{m/s}         & \qty{4.24}{kg}
      & \qty{4.72}{kg}        & \cellcolor{DiffGreen}$+0.48$
      ($+11.3\%$) & \qty{4.57}{kg}        & \qty{4.50}{kg}        &
      \cellcolor{DiffRed}$-0.07$ ($-1.6\%$) \\
      \bottomrule
    \end{tabular}
  }
  \vspace{1mm} \\
  {\footnotesize \raggedright Note: $\Delta=m_{\max}-m_{\min}$;
    positive values preserve the intended ordering, whereas negative
  values indicate reversal.\par}
\end{table*}

\subsection{Experiment 3: motion control and impact evaluation}
\label{sec:exp_motion}

This experiment tests whether a reflected-mass metric remains useful
when it is used as a control objective rather than only as an offline
safety indicator. In this setting, the metric should induce
predictable changes in the robot configuration and preserve its
max/min ordering as the robot moves toward impact. We therefore
compare the conventional MRM with the proposed $\gmrm[2]{\text{XZ}}$
in the same QP controller, asking whether GMRM yields more consistent
ordering and measurable differences in collision force.

Intuitively, the QP tracks the desired end-effector twist while using
redundancy to change the selected reflected-mass metric. Its linear
term biases the redundant motion along the metric gradient, either
increasing or decreasing the metric. The controller is formulated as
the following QP \cite{nocedal2006numerical}\cite{haviland2021neo}:

\begin{align} \label{eq:qp}
  \min_{\vct{x}} \quad f_o(\vct{x})
  &= \tfrac{1}{2} \vct{x}^\top \mathcal{Q} \vct{x} + \mathcal{C}^\top
  \vct{x}, \nonumber \\
  \text{s.t.} \quad &\mathcal{J} \vct{x} = \vct{\nu}, \\
  &\mathcal{X}^- \leq \vct{x} \leq \mathcal{X}^+
\end{align}
where the QP terms are
\begin{align*}
  \vct{x} &=
  \begin{pmatrix}
    \dq \\ \vct{\delta}
  \end{pmatrix} \in \RR[n+6],
  \\
  \mathcal{Q} &=
  \begin{pmatrix}
    \lambda_q\mat{I}_{n} & \mat{0}_{n\times6} \\
    \mat{0}_{6\times n} & \lambda_\delta\mat{I}_{6}
  \end{pmatrix} \in \RR[(n+6)\times(n+6)],
  \\
  \mathcal{J} &=
  \begin{pmatrix}
    \mat{J} & \mat{I}_{6}
  \end{pmatrix} \in \RR[6\times(n+6)],
  \\
  \mathcal{C} &=
  \begin{pmatrix}
    \pm\alpha\nabla\mathrm{m}(\q) \\
    \mat{0}_{6\times1}
  \end{pmatrix} \in \RR[n+6], \\
  \vct{\nu} &= \vct{\nu}^{*},
  \\
  \mathcal{X}^{\pm} &=
  \begin{pmatrix}
    \dq^{\pm} \\ \vct{\delta}^{\pm}
  \end{pmatrix} \in \RR[n+6].
\end{align*}
Here, $\vct{\delta}\in\RR[6]$ is a slack vector that preserves
feasibility when exact end-effector twist tracking conflicts with the
bounds. The equality constraint therefore tracks the desired twist
$\vct{\nu}=\vct{\nu}^{*}$ up to this slack term. The weights
$\lambda_q$ and $\lambda_\delta$ penalize joint velocity and slack,
respectively, and $\mathcal{X}^{\pm}$ encodes their lower and upper
bounds. The sign of $\pm\alpha$ sets the reflected-mass objective:
$-\alpha$ increases the selected metric, whereas $+\alpha$ decreases
it. For $\nabla\mathrm{m}(\q)$, a smooth eigenvalue floor avoids
threshold-induced finite-difference jumps; no such crossing occurred
in the reported trajectories.

\begin{figure}[t]
  \centering
  \includegraphics[width=0.9\columnwidth]{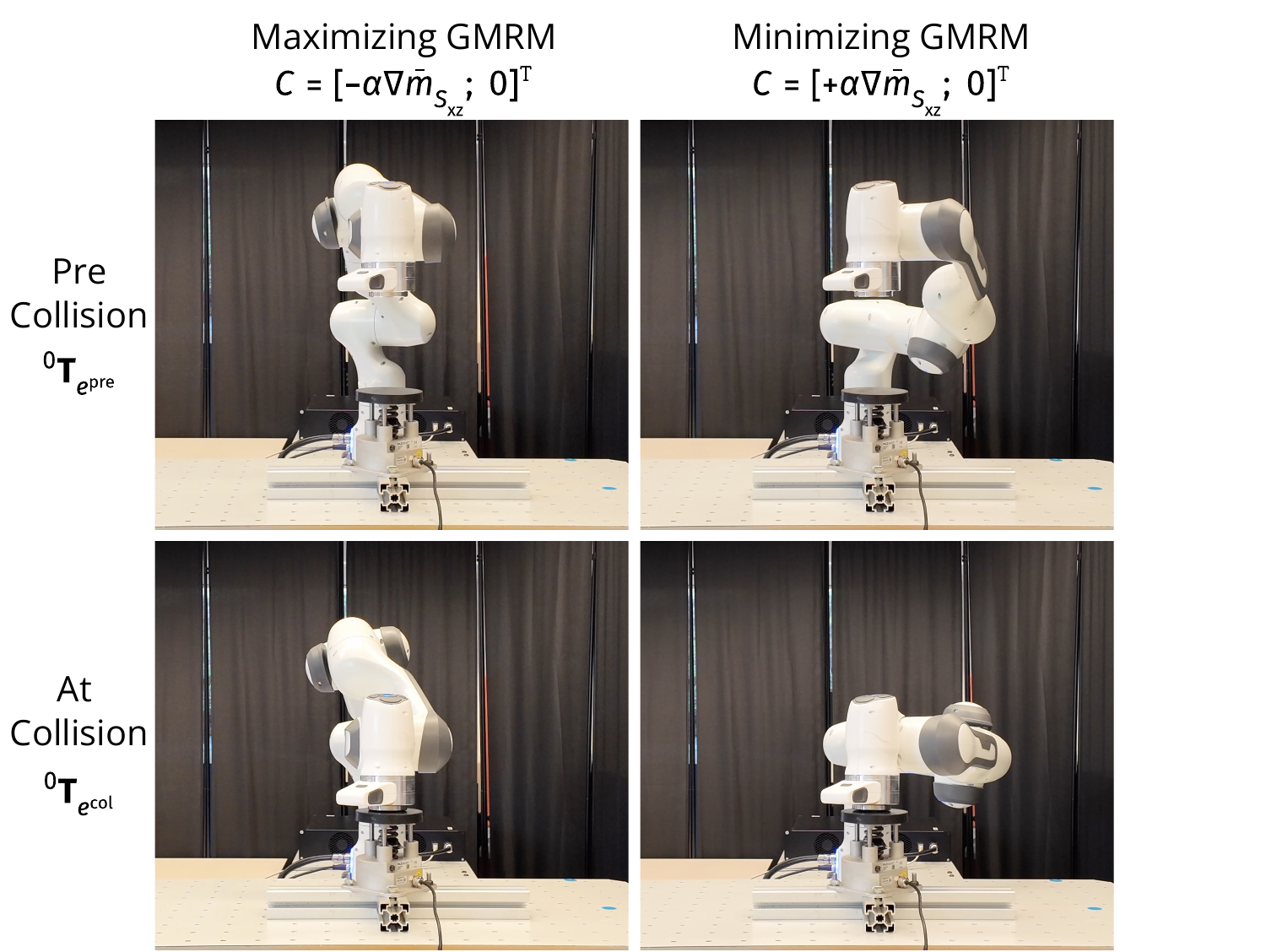}
  \caption{Motion-control and impact experiment with
    $\gmrm[2]{\text{XZ}}$ optimization. The left and right columns show
    configurations generated by maximizing and minimizing the metric,
    respectively. The top and bottom rows correspond to the
    pre-collision pose $\T{0}{e^{\text{pre}}}$ and the collision pose
    $\T{0}{e^{\text{col}}}$. Impact outcomes are measured by the PRMS
  \cite{pilz_prms}.}
  \label{fig:exp4_impact}
\end{figure}

We use the X--Z plane to examine how the averaging domain
affects reflected-mass-based motion optimization. We compare
full-space MRM and planar GMRM as control objectives, then measure
collision forces for the GMRM-optimized configurations using the Pilz
Robot Measurement System (PRMS) \cite{pilz_prms}. This plane is
defined in the frame shown in Fig.~\ref{fig:two_panda}. Impacts are
directed along its negative $z$-axis, which lies in this plane, so
that forces are compared along the same direction across
configurations. Only the metric and optimization direction are
changed: MRM $\mrm$ versus $\gmrm[2]{\text{XZ}}$, with ``max'' and
``min'' denoting increasing and decreasing objectives during the motion.

As illustrated in Fig.~\ref{fig:exp4_impact}, the motion consists of
two phases. In phase~(a), the robot moves from its initial
configuration to the predefined pre-collision pose
$\T{0}{e^{\text{pre}}}$ determined by Eq.~\ref{eq:qp} and
position-based servoing (PBS) \cite{haviland2021neo}
\cite{haviland2022holistic}, with $\vct{\nu}^* =
\beta\psi((\T{0}{e})^{-1} \cdot \T{0}{e^{\text{pre}}})$. Here,
$\beta$ is a positive gain, $\T{0}{e}$ is the current end-effector
pose, and $\psi(\cdot)$ maps the pose error to a spatial twist command.

In phase~(b), the robot moves from $\T{0}{e^{\text{pre}}}$ to the
collision pose $\T{0}{e^{\text{col}}}$ while tracking a constant
desired twist $\vct{\nu}^* = \vct{\nu}_{\text{c}}$, whose
translational component $\vct{v}_{\text{c}}$ points along the
base-frame negative $z$-direction and whose angular component is
zero. The commanded end-effector speeds are
$|\vct{v}_{\text{c}}|=0.3~\mathrm{m\,s}^{-1}$ and
$0.5~\mathrm{m\,s}^{-1}$. We used the robot Jacobian to
estimate approach velocities from the recorded joint states. The mean
estimated approach speeds differed from the commanded values by less than 2\%.

Within each motion phase, all configurations use the same
control formulation and gain rules, collision thresholds, and PRMS
force-measurement procedure. Both phases use
$\lambda_\delta=1/e_{\mathrm{pose}}$, where $e_{\mathrm{pose}}$ is
the total pose error. Phase~(a) uses
$(\lambda_q,\alpha,\beta)=(0.01,0.55,20)$, and phase~(b) uses
$(\lambda_q,\alpha)=(0.001,0.001)$. The robot's built-in Cartesian
collision reflex stops the motion without an additional post-contact
control strategy. The contact-to-reflex delay was not measured
separately. Under these conditions, the recorded forces reflect the
combined response of the robot and contact system.

Table~\ref{tab:ordering} compares reflected mass at the
pre-collision and collision
configurations.\SupplementaryNote{} Both
metrics preserve the intended ordering at the pre-collision pose, but
this ordering is not equally preserved during the subsequent motion
toward impact. For $\gmrm[2]{\text{XZ}}$, the ordering remains
consistent at the collision configuration for both tested velocities,
with positive differences of approximately $0.50~\si{kg}$. In
contrast, for $\mrm$, the ordering reverses at the collision
configuration, with negative differences for both velocities. These
results indicate that, under the same controller structure and
parameter settings, $\gmrm[2]{\text{XZ}}$ better preserves the
intended ordering between the metric-increasing and metric-decreasing
objectives along this impact trajectory than $\mrm$.

\begin{figure}[t]
  \centering
  \includegraphics[width=0.9\columnwidth]{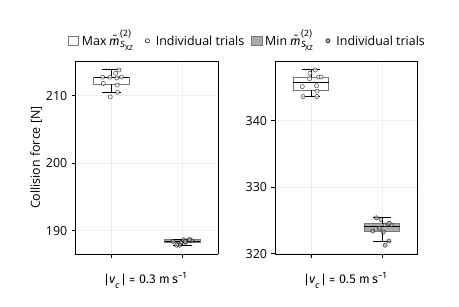}
  \caption{Collision-force distributions for configurations that
    maximize and minimize $\gmrm[2]{\text{XZ}}$, at impact speeds
    $|\vct{v}_{\text{c}}|=0.3$ (left) and
    $|\vct{v}_{\text{c}}|=0.5~\si{m/s}$ (right), with 10 trials
    per condition overlaid. Maximizing $\gmrm[2]{\text{XZ}}$ yields
  higher collision forces at both speeds.}
  \label{fig:exp4_boxplot}
\end{figure}

Fig.~\ref{fig:exp4_boxplot} reports the collision forces
measured for the GMRM-minimizing and GMRM-maximizing configurations.
The two GMRM objectives select postures with different reflected mass
in the impact-relevant X--Z plane: increasing $\gmrm[2]{\text{XZ}}$
leads to a posture with larger average reflected mass in this plane,
whereas decreasing it leads to a posture with smaller average reflected mass.

At both commanded speeds, higher $\gmrm[2]{\text{XZ}}$ values
at the collision pose coincide with higher measured collision forces.
At $|\vct{v}_{\text{c}}|=0.3~\mathrm{m\,s}^{-1}$, the collision force
increases from $188.3 \pm 0.3~\si{N}$ to $212.2 \pm 1.3~\si{N}$ as
$\gmrm[2]{\text{XZ}}$ increases from $4.49~\si{kg}$ to
$4.99~\si{kg}$. At $|\vct{v}_{\text{c}}|=0.5~\mathrm{m\,s}^{-1}$, the
collision force increases from $323.7 \pm 1.3~\si{N}$ to $345.6 \pm
1.4~\si{N}$ as $\gmrm[2]{\text{XZ}}$ increases from $4.53~\si{kg}$ to
$5.02~\si{kg}$. These measurements show that the GMRM ordering in
Table~\ref{tab:ordering} is accompanied by corresponding differences
in collision force. The same ordering holds along the impact
direction itself: at both tested velocities, {$m_u(\q,-\vct{e}_z)$}
rounds to \mbox{\qty{2.99}{kg}} for the GMRM-minimizing configuration
and \mbox{\qty{3.24}{kg}} for the GMRM-maximizing configuration. In
this experiment, the subspace-averaged metric {$\gmrm[2]{\text{XZ}}$}
serves as the control objective, while {$m_u(\q,\vct{u})$}
characterizes reflected mass along the known impact
direction~\mbox{\cite{steinecker2022mean}}.

\section{Conclusion}
\label{sec:conclusion}

We have introduced a dimension-adaptive generalized mean
reflected mass (GMRM) that averages reflected mass over a reachable or
task-specified translational subspace. The formulation excludes
unreachable or task-irrelevant directions, recovers MRM in
full-rank three-dimensional spaces, and admits closed-form
expressions for one- and two-dimensional subspaces.

Experiments showed that GMRM remains finite at a rank-deficient
SCARA configuration and captures directional trade-offs obscured by
full-space averaging on the Panda. Along the tested impact
trajectory, GMRM preserved the intended metric ordering, whereas MRM
reversed it. Higher GMRM values coincided with higher collision
forces at both speeds. These findings support aligning the averaging
domain with expected contact directions. Future work will explore
safety-oriented motion planning and control, including impact
analysis and post-contact reaction.

\section*{Acknowledgment}
The authors used OpenAI Codex and Anthropic Claude to help
polish and organize the manuscript, verify data, reorganize code, and
develop the supplementary website. They take responsibility for all content.

\bibliographystyle{ieeetr}
\bibliography{reference}
\end{document}